\documentclass[11pt]{article}

\usepackage[preprint]{acl}

\usepackage{times}
\usepackage{latexsym}

\usepackage{multirow}
\usepackage{enumitem}
\usepackage{subcaption}
\usepackage{amssymb, amsmath,fge}
\usepackage{booktabs}
\usepackage{tikz}
\usetikzlibrary{positioning, shapes.geometric, arrows.meta, fit, calc}
\tikzset{
  block/.style = {rectangle, draw, rounded corners, align=center, minimum width=2.4cm, minimum height=1.1cm, fill=blue!10},
  observed/.style = {rectangle, draw, align=center, minimum width=2.4cm, minimum height=1.1cm, fill=red!10},
  ellipsebox/.style = {draw, ellipse, minimum width=3.5cm, minimum height=2cm, dashed, fill=gray!5},
  dot/.style = {circle, fill=black, inner sep=0pt, minimum size=4pt},
  arrow/.style = {->, thick, >=Latex},
  simline/.style = {dashed, gray}
}
\usepackage{pgfplots}
\usepackage[most]{tcolorbox}

\pgfplotsset{compat=1.18}

\usepackage[table,xcdraw]{xcolor}

\usepackage[T1]{fontenc}

\usepackage[utf8]{inputenc}

\usepackage{microtype}

\usepackage{inconsolata}

\usepackage{graphicx}

\title{CLARA: Clarification-Driven Measurement of Input Ambiguity in LLMs}

\author{
\textbf{Félix Rosseeuw\textsuperscript{1}},
\textbf{Adil Bahaj\textsuperscript{2}},
\textbf{Mounir Ghogho\textsuperscript{2}},
\\
\textsuperscript{1}École Polytechnique,
\textsuperscript{2}College of Computing, University Mohammed VI Polytechnic,}

\begin{document}
\maketitle
\begin{abstract}
Instead of relying on traditional answer variability across query reformulations, we evaluate natural language ambiguity in large language models directly through model-generated clarifications. We hypothesize that vague inputs induce greater uncertainty, manifesting as increased semantic diversity in the clarifying questions an LLM produces. By applying simple semantic similarity metrics to these clarifications without requiring downstream answers, we identified a consistent, model-dependent relationship between input ambiguity and clarification dispersion. Our findings demonstrate that the semantic spread of generated clarifications provides a lightweight, model-conditional signal of how LLMs externalize interpretive uncertainty, independent of task-specific answers or downstream performance.
\end{abstract}
\section{Introduction}

Large language models (LLMs) have demonstrated strong performance on a wide range of open- and closed-domain question answering benchmarks when provided with well-specified inputs \citep{chung2024scaling, hoffmann2022training, pan2023kwaiagents}. This success is largely driven by rich semantic representations learned from large-scale corpora. In real-world use, however, natural language queries are frequently vague or underspecified, failing to clearly indicate a single intended meaning. For example, the query “When did he visit Australia?” leaves the referent unspecified, while “How can I get a lift?” admits multiple plausible interpretations, from requesting transportation to seeking emotional support.

Ambiguity poses a fundamental challenge for LLMs, not only because it can lead to unreliable outputs, but also because it obscures how models internally represent uncertainty. Rather than explicitly expressing uncertainty or seeking clarification, LLMs often commit to a single, most probable interpretation \citep{jiang2021can, liao2023proactive}. Existing work has addressed ambiguity by prompting clarifying questions \citep{kuhn2022clam, deng2023prompting, cole2023selectively} or by detecting ambiguity through variability in model answers across reformulations \citep{hou2024decomposing, kuhnsemantic, tian2023just, shi2025ambiguity}. These approaches are effective for downstream tasks, but they implicitly treat clarification as a means to an end, rather than as a behavioral signal that reflects a model’s internal uncertainty.

We propose a conceptual shift in evaluating natural language ambiguity by examining the structure of the clarification space itself rather than relying on answer variability or correctness. Under this framework, the diversity of model-generated clarifications serves as a direct externalization of interpretive uncertainty, capturing how a model enumerates and differentiates potential query interpretations before committing to a final answer. We operationalize this perspective by measuring the semantic dispersion of generated clarifications under a fixed elicitation protocol using simple similarity-based metrics. Our empirical findings demonstrate that more ambiguous inputs consistently elicit a broader range of clarifications, though the strength and form of this relationship vary depending on the model, dataset, and prompt formulation.

Overall, our findings suggest that clarification diversity is best understood as a \emph{model-conditional behavioral signal} rather than an intrinsic property of the input alone. When interpreted in this way, the clarification space provides a principled lens for probing ambiguity, comparing models, and studying how uncertainty is represented and expressed in LLM behavior. This work thus contributes a new conceptual perspective for ambiguity analysis, with empirical results serving to ground and illustrate the proposed perspective.

\section{Previous Literature}

Ambiguity poses a long-standing challenge across diverse natural language understanding tasks, including syntactic and semantic parsing \citep{koller2008regular}, open-domain and conversational question answering \citep{min2020ambigqa, cole2023selectively, guo2021abg}, and natural language inference \citep{liu2023we}. Early research primarily focused on mitigating ambiguity and evaluating model robustness, with efforts such as AmbigQA \citep{min2020ambigqa} demonstrating that traditional question answering models often produce overconfident and underspecified answers when encountering inherently ambiguous inputs.

Recent studies have shifted toward quantifying ambiguity directly through model behavior, frequently leveraging output variability as a proxy for uncertainty. Key methodologies include estimating aleatoric uncertainty within answer distributions \citep{hou2024decomposing}, measuring semantic entropy over model generations \citep{kuhnsemantic}, and eliciting scalar judgments or confidence estimates directly from models \citep{tian2023just}. Additional directions investigate how ambiguity interacts with contextual variations \citep{shi2025ambiguity} or focus on specific linguistic phenomena such as temporal expressions \citep{piryani2024detecting}.

While these approaches provide valuable insights, they predominantly operate within the \emph{answer space}, treating ambiguity as something to be inferred from variability in final responses or confidence signals. Clarifications, when generated, are typically used as intermediate tools to improve downstream performance rather than as primary objects of analysis.

Our work focuses on the clarification space as a direct source of insight into input ambiguity in large language models. Rather than measuring uncertainty or diversity within generated answers, we evaluate the quantity and semantic diversity of clarification questions produced in response to underspecified queries. This approach directly probes how models enumerate and differentiate plausible interpretations prior to committing to a final response. By empirically evaluating clarification diversity across multiple models and datasets, this perspective complements traditional answer-based ambiguity analyses and provides a more comprehensive understanding of how language models represent and process ambiguous language.

\section{Methodology}
\subsection{Motivation}

\begin{figure}[t]
    \centering
    \includegraphics[scale=0.55, angle=90]{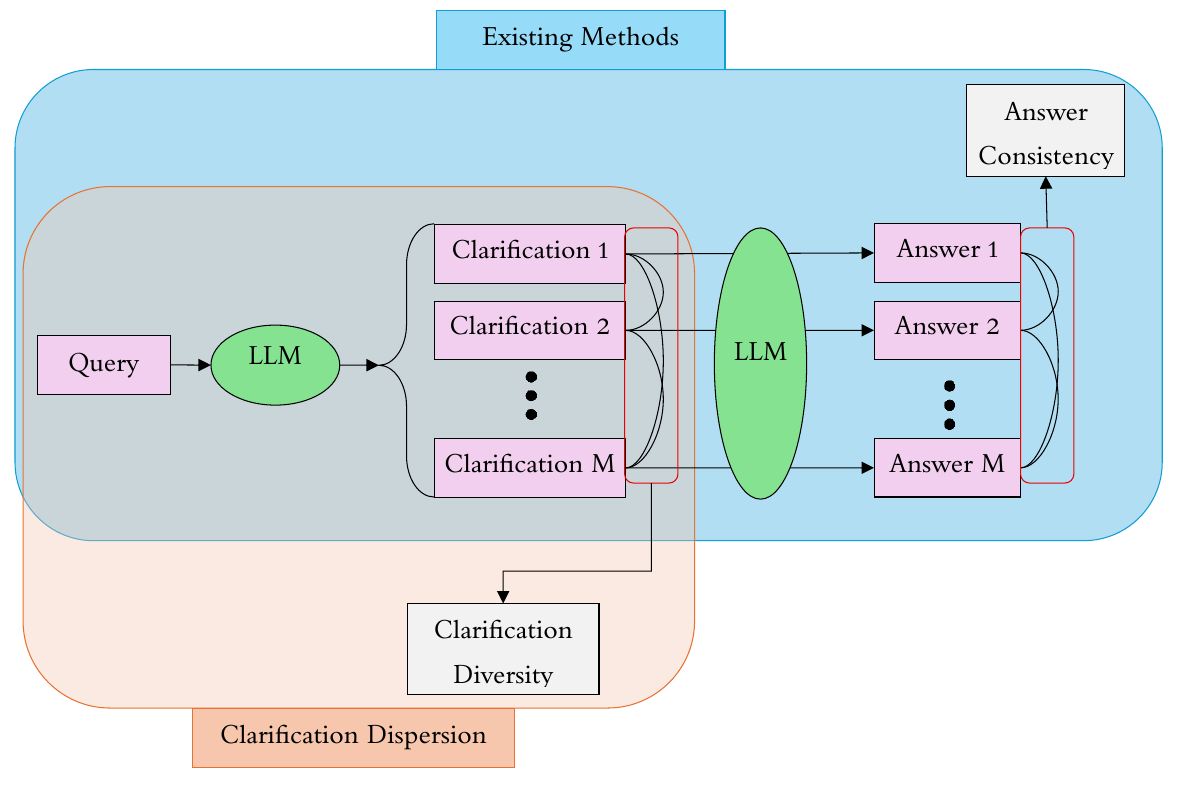}
    \caption{\textbf{Comparison of ambiguity analysis paradigms in LLMs}. Traditional methods infer ambiguity by comparing answers from multiple disambiguated reformulations. The clarification-centric view instead examines the semantic diversity of generated clarification questions as a direct indicator of interpretive uncertainty, without generating answers.}
    \label{fig:main_system}
\end{figure}

Existing approaches to ambiguity classification in large language models primarily rely on answer-based, two-stage pipelines that infer ambiguity through output variability in final answers, neglecting signals expressed earlier in the clarification space. Empirical evidence on the AmbigQA dataset \citep{min2020ambigqa} reveals that ambiguous inputs systematically elicit a larger number of clarification questions with greater semantic diversity, whereas unambiguous inputs produce fewer and more homogeneous requests (Figures~\ref{fig:clarification-by-llm-num} and~\ref{fig:clarification-by-llm-sim}). Motivated by these recurring patterns, we propose a clarification-centered paradigm that directly quantifies a model's interpretive uncertainty by analyzing the count and semantic variability of generated clarifications under repeated stochastic sampling, bypassing the need for downstream answer generation and comparison (Figure~\ref{fig:main_system}).

\begin{figure*}[t]
    \begin{subfigure}[b]{0.46\textwidth}
        \begin{tikzpicture}
        \begin{axis}[
            height=4cm,
            ybar=0pt,
            bar width=12pt,
            ymin=0, ymax=5.1,
            ytick={0,1,2,3,4,5},
            ylabel={Mean \# Clarifications},
            width=\linewidth,
            height=6cm,
            enlarge x limits=0.15,
            grid=major,
            grid style=dashed,
            symbolic x coords={o4-mini, gpt-4o-mini, llama-4-scout-17b, magistral-small,qwen3-32b},
            xtick=data,
            xticklabel style={
            font=\scriptsize,
            rotate=30,
            anchor=east},
            legend style={at={(0.5,1.1)}, anchor=south, legend columns=2},
            nodes near coords,
            nodes near coords style={font=\scriptsize},
            every node near coord/.append style={
                /pgf/number format/.cd,
                use comma,
                1000 sep={\,},
                fixed,
                precision=1
            },
            xticklabel style={font=\scriptsize},
        ]
        
        \addplot+[style={fill=black!30}] coordinates {
            (o4-mini, 3.58199)
            (gpt-4o-mini, 3.654)
            (llama-4-scout-17b, 3.77399)
            (magistral-small, 4.496)
            (qwen3-32b, 2.666)
        
        };
        
        \addplot+[style={fill=gray!60}] coordinates {
            (o4-mini, 2.8399)
            (gpt-4o-mini, 3.400)
            (llama-4-scout-17b, 2.971)
            (magistral-small, 4.02)
            (qwen3-32b, 2.235)
        
        };
        
        \legend{Ambiguous, Unambiguous}
        \end{axis}
        \end{tikzpicture}
        \caption{Average number of clarifications per LLM for ambiguous and unambiguous questions from the AmbigQA dataset \citep{min2020ambigqa}.}
        \label{fig:clarification-by-llm-num}
    \end{subfigure}
    \hfill 
    \begin{subfigure}[b]{0.46\textwidth}
        \begin{tikzpicture}
        \begin{axis}[
            height=4cm,
            ybar=0pt,
            bar width=12pt,
            ymin=0, ymax=1.1,
            ytick={0.2,0.4,0.6,0.8,1},
            ylabel={Mean similarity between Clarifications},
            width=\linewidth,
            height=6cm,
            enlarge x limits=0.15,
            grid=major,
            grid style=dashed,
            symbolic x coords={o4-mini, gpt-4o-mini, llama-4-scout-17b, magistral-small,qwen3-32b},
            xtick=data,
            xticklabel style={
            font=\scriptsize,
            rotate=30,
            anchor=east},
            legend style={at={(0.5,1.1)}, anchor=south, legend columns=2},
            nodes near coords,
            nodes near coords style={font=\scriptsize},
            every node near coord/.append style={
                /pgf/number format/.cd,
                use comma,
                1000 sep={\,},
                fixed,
                precision=2
            },
            xticklabel style={font=\scriptsize},
        ]
        
        \addplot+[style={fill=black!30}] coordinates {
            (o4-mini, 0.540)
            (gpt-4o-mini, 0.664)
            (llama-4-scout-17b, 0.685)
            (magistral-small, 0.558)
            (qwen3-32b, 0.618)
        
        };
        
        \addplot+[style={fill=gray!60}] coordinates {
            (o4-mini, 0.682)
            (gpt-4o-mini, 0.770)
            (llama-4-scout-17b, 0.728)
            (magistral-small, 0.671)
            (qwen3-32b, 0.723)
        
        };
        
        \legend{Ambiguous, Unambiguous}
        \end{axis}
        \end{tikzpicture}
        \caption{Average similarity between clarifications per LLM for ambiguous and unambiguous questions from the AmbigQA dataset \citep{min2020ambigqa}.}
        \label{fig:clarification-by-llm-sim}
    \end{subfigure}
    \caption{Clarification Diversity (frequency) and Semantic Dispersion (similarity) of LLMs on Ambiguous vs. Unambiguous Questions (AmbigQA).}
    \label{fig:clarification-by-llm}
\end{figure*}

\subsection{Approach}

\subsubsection{Clarification Generation}

Let $q$ denote an input query, which may be either a question or an instruction. To empirically characterize how an LLM explores possible interpretations of $q$, we prompt the model with a clarification prompt $\mathbf{p}(q)$ multiple times. Each sampling attempt yields a clarification batch:
\[
C_i^{(q)} = \{c_{ij}^{(q)}\}_j \quad \text{for } i \in [1, N],
\]
where $i$ indexes the sampling attempt. The prompt $\mathbf{p}$ is constructed to encourage semantic variety among clarifications without constraining the exact number of generated items. Example prompt templates for question and instruction inputs are shown in Figures~\ref{fig:clarification-prompt} and~\ref{fig:inference_prompt_inst} in the appendix.

This repeated sampling does not aim to optimize a downstream task; rather, it allows us to observe the range of clarifications a model considers plausible, forming the basis for characterizing ambiguity.

\subsubsection{Semantic Dispersion Scoring}

To analyze how broadly an LLM’s clarifications vary, we define scores that capture semantic dispersion within clarification batches and, in turn, for the overall query.

\paragraph{Clarification Batch Score} Given a batch of clarifications $C_i^{(q)}$, we define the dispersion score:
\begin{equation}
    \label{eq:g_score}
    g(C_i^{(q)}) = \sum_{(c_{ij}^{(q)},\,c_{ij'}^{(q)}) \in C_i^{(q)} \times C_i^{(q)}} \left(1 - \operatorname{sim}(c_{ij}^{(q)}, c_{ij'}^{(q)})\right),
\end{equation}
where $\operatorname{sim}(\cdot,\cdot)$ denotes a semantic similarity function between two clarifications. The sum of inverse similarity values reflects both the number of clarifications and their semantic diversity: higher $g(C_i^{(q)})$ indicates a broader set of distinct interpretations suggested by the model.

To estimate functional equivalence among generated clarifications, semantic similarity is computed exhaustively across all ordered clarification pairs using a BERT-based model fine-tuned on the Quora Question Pairs (QQP) dataset \citep{sharma2019natural}. Yielding scores bounded in $[0,1]$ where lower values represent greater semantic distinction, this metric acts as a practical proxy for functional similarity despite potential domain mismatch on instruction inputs.

The resulting batch dispersion score serves as a continuous empirical measure of interpretive variation rather than a deployable classifier, aiming to characterize the breadth of a model's clarification behavior for a query. To establish construct validity and confirm that this signal reflects ground-truth ambiguity, its discriminative alignment with human-annotated ambiguity labels is evaluated using standard ranking and classification metrics, specifically AUROC and F1 scores.

\paragraph{Aggregated Query Score} To summarize interpretive variation across multiple clarification attempts, the Clarification Dispersion (CD) measure aggregates batch dispersion scores across $N$ independent sampling attempts. Formally, the score is defined as:
\begin{equation}
    \operatorname{Score}(q) = \text{Agg}\big(\{f(g(C_i^{(q)}))\}_{i=1}^N\big),
\end{equation}
where $f(x)=\log(1+x)$ compresses the scale of batch dispersion scores and $\text{Agg}$ denotes the mean. Using the mean aggregation function mitigates variance from stochastic sampling, yielding a stable characterization of model behavior wherein higher CD values indicate broader exploration of alternative interpretations corresponding to greater input ambiguity, while lower values reflect more constrained interpretive behavior.

When applied to instruction-style inputs, semantic variation often captures procedural or goal-level differences rather than paraphrastic equivalence. Because the underlying QQP-trained similarity model was optimized for question paraphrase detection, it provides an approximate measure of semantic divergence in this domain. Consequently, clarification dispersion scores for instruction inputs should be interpreted relative to this approximation regardless of the observed signal strength.
\section{Experiments and Results}

    \subsection{Datasets}
    
    To empirically characterize how different models reflect ambiguity in their clarification behavior, we evaluate on two established ambiguity benchmarks. AmbigQA \citep{min2020ambigqa} contains naturally ambiguous questions with multiple plausible answers. Following prior work \citep{hou2024decomposing}, we sample 200 examples from AmbigQA's validation split for analysis. AmbigInst \citep{hou2024decomposing} consists of instruction‐style inputs exhibiting varying degrees of interpretive underspecification; we use the full set of 364 examples. These datasets allow us to observe how clarification dispersion and other behavior patterns vary with known ambiguity levels in both question and instruction formats.
    
    \subsection{Models}
    
    To characterize ambiguity representation across model classes, we analyze clarification behavior from a diverse set of LLMs. These include o4-mini and gpt-4o-mini \citep{hurst2024gpt} accessed via the OpenAI API, as well as llama-4-scout-17b and qwen3-32b accessed via Groq infrastructure, and magistral-small \citep{rastogi2025magistral} via Mistral. Comparing behavior across these models enables us to identify both common patterns and model-specific differences in how semantic dispersion in clarifications correlates with input ambiguity.
    
    \subsection{Baselines}
    
    In addition to our clarification‐based characterization, we include several established ambiguity indicators for comparative analysis: a) \textbf{Ask4conf} \citep{tian2023just}, which elicits LLM self-reported confidence scores as a proxy for interpretive uncertainty. b) \textbf{Aleatoric Uncertainty (AU)} and \textbf{Total Uncertainty (TU)} \citep{hou2024decomposing}, which decompose model uncertainty by generating disambiguated reformulations and aggregating answer distributions via ensembling.
    
    \subsection{Experimental Setting}
    Experiments were conducted in a Colab environment using API access to OpenAI, Groq, and Mistral services, utilizing a BERT-based similarity model fine-tuned on the QQP dataset\footnote{\url{https://huggingface.co/rambodazimi/bert-base-uncased-finetuned-FFT-QQP}} to compute semantic similarity among generated clarifications. For prompting protocols, AmbigQA uses an 8-shot context of retrieved similar ambiguous and unambiguous questions from its training split to stabilize behavior, while AmbigInst follows prior practice \citep{hou2024decomposing} by omitting few-shot exemplars due to the simplicity of its instruction-style prompt format. 

    Clarification characterization sets the number of clarification batches to $N = 5$, sampling models at a temperature of 1, with the exception of \texttt{gpt-4o-mini}, which uses a temperature of 0.5 based on manual calibration. Performance is evaluated across five independent runs, reporting means and standard deviations for both AUROC and best F1 scores. Following the best-threshold protocol of \citep{hou2024decomposing}, F1 scores are computed at the optimal evaluation threshold as an optimistic upper bound for comparison with prior work. Primary conclusions rely on AUROC, as it provides a threshold-independent metric unaffected by model- and dataset-specific threshold variation.

    \subsection{Results}

    Table~\ref{tab:merged-results} summarizes our empirical analysis of ambiguity signals in clarifications across models and datasets.
    
    \textbf{1) Patterns in Question Ambiguity}    
    Evaluating clarification dispersion (CD) on questions from the AmbigQA dataset across five LLMs demonstrates that higher CD scores consistently align with higher ground-truth ambiguity. When benchmarked against established uncertainty indicators such as Aleatoric Uncertainty (AU), Total Uncertainty (TU), and Ask4conf using AUROC and F1 scores, CD provides a reliable signal of query ambiguity. This pattern is particularly strong for \texttt{o4-mini}, where CD achieves an AUROC of $0.727 \pm 0.014$ and an F1 score of $0.736 \pm 0.009$, showing that the semantic spread and quantity of generated clarifications directly reflect input ambiguity.  Across other models, such as \texttt{gpt-4o-mini} and \texttt{magistral-small}, CD signals align closely with ambiguity labels and frequently outperform answer-based uncertainty metrics in consistency. While answer-based AU occasionally yields a slightly stronger signal for \texttt{llama-4-scout-17b}, CD remains comparably informative with F1 scores clustering near other indicators. Additionally, low standard deviations across independent runs (such as \texttt{o4-mini}'s AUROC std of 0.014) confirm that clarification dispersion behavior is highly consistent within each model despite inherent sampling randomness.\\
    
    \textbf{2) Interpreting Instruction Ambiguity}  
    Instruction-style inputs, such as those found in AmbigInst, introduce unique challenges including goal ambiguity, underspecified constraints, and procedural interpretations. In this context, Clarification Dispersion (CD) functions as an ambiguity signal whose effectiveness depends on model generation patterns and the chosen similarity metric. For \texttt{o4-mini}, CD shows strong alignment with ground-truth instruction ambiguity, achieving an AUROC of $0.891 \pm 0.006$ and an F1 score of $0.847 \pm 0.008$ because its generated clarifications vary along critical intent dimensions like rephrased goals. Conversely, for other models, answer uncertainty approaches like Total Uncertainty (TU) can produce stronger signals than semantic dispersion. This difference is driven by a domain mismatch in the QQP similarity model, which is fine-tuned for question paraphrases rather than procedural instruction reformulations. Because QQP-trained metrics can underestimate goal-level divergence, accurately capturing interpretive uncertainty requires both model-aligned clarification behavior and semantic similarity measures calibrated to procedural framing.\\


    \begin{table}[t]
    \centering
    %
    \scalebox{0.7}{
    \setlength{\tabcolsep}{2pt}
    \begin{tabular}{llcccc}
    \toprule
    \multirow{2}{*}{\rotatebox[origin=c]{90}{\textbf{Model}}} & \multirow{2}{*}{\rotatebox[origin=c]{90}{\textbf{Method}}} 
      & \multicolumn{2}{c}{\textbf{AmbigQA (200 qns)}} 
      & \multicolumn{2}{c}{\textbf{AmbigInst (364 qns)}} \\
    \cmidrule(lr){3-4} \cmidrule(lr){5-6}
     & & \textbf{AUROC} & \textbf{F1} & \textbf{AUROC} & \textbf{F1} \\
    \midrule
    \multirow{4}{*}{\rotatebox[origin=c]{90}{o4-mini}}    
      & CD & {\color{blue}\textbf{0.727 $\pm$ 0.014}} & {\color{blue}\textbf{0.736 $\pm$ 0.009}} & {\color{blue}\textbf{0.891 $\pm$ 0.006}} & {\color{blue}\textbf{0.847 $\pm$ 0.008}} \\
      & AU & 0.623 $\pm$ 0.040 & 0.674 $\pm$ 0.007 & 0.712 $\pm$ 0.010 & \underline{0.734 $\pm$ 0.000} \\
      & TU & 0.610 $\pm$ 0.026 & \underline{0.688 $\pm$ 0.014} & 0.741 $\pm$ 0.011 & \underline{0.734 $\pm$ 0.000} \\
      & A4C & \underline{0.643 $\pm$ 0.015} & 0.667 $\pm$ 0.000 & \underline{0.771 $\pm$ 0.010} & 0.731 $\pm$ 0.003 \\
    \cmidrule(lr){1-6}
    \multirow{4}{*}{\rotatebox[origin=c]{90}{Gpt-4o-mini}} 
      & CD & \textbf{0.652 $\pm$ 0.024} & \textbf{0.690 $\pm$ 0.016} & 0.751 $\pm$ 0.013 & 0.740 $\pm$ 0.013 \\
      & AU & 0.574 $\pm$ 0.025 & 0.667 $\pm$ 0.000 & \underline{0.823 $\pm$ 0.010} & \underline{0.802 $\pm$ 0.012} \\
      & TU & 0.574 $\pm$ 0.026 & 0.667 $\pm$ 0.000 & \textbf{0.824 $\pm$ 0.011} & \textbf{0.802 $\pm$ 0.012} \\
      & A4C & \underline{0.574 $\pm$ 0.018} & \underline{0.667 $\pm$ 0.000} & 0.559 $\pm$ 0.003 & 0.729 $\pm$ 0.000 \\
    \cmidrule(lr){1-6}
    \multirow{4}{*}{\rotatebox[origin=c]{90}{\parbox{2cm}{\centering Llama-4-\\scout-17b}}} & CD & \underline{0.645 $\pm$ 0.016} & 0.687 $\pm$ 0.008 & 0.762 $\pm$ 0.014 & 0.772 $\pm$ 0.010 \\
      & AU & \textbf{0.672 $\pm$ 0.028} & \textbf{0.700 $\pm$ 0.025} & \underline{0.805 $\pm$ 0.006} & \underline{0.781 $\pm$ 0.003} \\
      & TU & 0.639 $\pm$ 0.017 & \underline{0.688 $\pm$ 0.017} & \textbf{0.807 $\pm$ 0.006} & \textbf{0.783 $\pm$ 0.003} \\
      & A4C & 0.560 $\pm$ 0.018 & 0.667 $\pm$ 0.000 & 0.558 $\pm$ 0.006 & 0.729 $\pm$ 0.000 \\
    \cmidrule(lr){1-6}
    \multirow{4}{*}{\rotatebox[origin=c]{90}{\parbox{2cm}{\centering Magistral\\-small}}}& CD & \textbf{0.658 $\pm$ 0.018} & \textbf{0.692 $\pm$ 0.005} & 0.808 $\pm$ 0.013 & 0.783 $\pm$ 0.005 \\
      & AU & \underline{0.639 $\pm$ 0.033} & \underline{0.675 $\pm$ 0.010} & \underline{0.831 $\pm$ 0.018} & \underline{0.816 $\pm$ 0.016} \\
      & TU & 0.618 $\pm$ 0.023 & 0.674 $\pm$ 0.009 & \textbf{0.836 $\pm$ 0.018} & \textbf{0.820 $\pm$ 0.015} \\
      & A4C & 0.552 $\pm$ 0.015 & 0.667 $\pm$ 0.000 & 0.605 $\pm$ 0.027 & 0.729 $\pm$ 0.000 \\
    \cmidrule(lr){1-6}
    \multirow{4}{*}{\rotatebox[origin=c]{90}{Qwen3-32b}} 
      & CD & \textbf{0.652 $\pm$ 0.008} & \textbf{0.692 $\pm$ 0.006} & 0.759 $\pm$ 0.016 & 0.746 $\pm$ 0.011 \\
      & AU & \underline{0.646 $\pm$ 0.020} & \underline{0.669 $\pm$ 0.004} & \textbf{0.823 $\pm$ 0.016} & \textbf{0.797 $\pm$ 0.002} \\
      & TU & 0.622 $\pm$ 0.025 & 0.673 $\pm$ 0.008 & \underline{0.823 $\pm$ 0.016} & \underline{0.796 $\pm$ 0.018} \\
      & A4C & 0.553 $\pm$ 0.014 & 0.667 $\pm$ 0.000 & 0.665 $\pm$ 0.015 & 0.729 $\pm$ 0.000 \\
    \bottomrule
    \end{tabular}}
    \caption{Mean $\pm$ std of AUROC and F1 scores for each model and method on the AmbigQA (200 questions) and AmbigInst (364 questions) datasets. The best-performing approach for each model is in bold; the second best is underlined. The best overall across datasets is bold and in blue. A4C refers to Ask4conf.}
    \label{tab:merged-results}
\end{table}

    \subsection{Computational Complexity}
        Section~\ref{app:complexity} of the appendix compares the API call and token usage requirements of clarification-based dispersion (CD) against answer-variation-based uncertainty (AU). CD demonstrates a significantly lighter computational footprint, requiring only five API calls per query compared to AU, which requires between 33.9 and 43.3 calls. This efficiency arises because CD focuses directly on sampling interpretive variation within the clarification space, bypassing the need to generate and reconcile downstream answers. Consequently, CD isolates semantic diversity more clearly through fewer model interactions, whereas AU mixes clarification sampling with downstream answer generation, increasing sampling complexity and obscuring pure ambiguity signals.
    
    \subsection{Effect of Prompt Design on Interpretive Variation}

    Evaluating prompt design on the AmbigQA dataset indicates that incorporating diversity-oriented instructions significantly alters how large language models express interpretive uncertainty. Contrasting a baseline prompt with a diversity-focused prompt (Figure~\ref{fig:clarification-prompt}) demonstrates that simple prompt adjustments increase both the volume and semantic spread of generated clarification questions (Table~\ref{tab:diverse-res-cla}). Higher Clarification Dispersion (CD) scores reflect this expanded exploration of alternative interpretation hypotheses, an effect that is especially pronounced in \texttt{o4-mini}. Conversely, answer-based metrics like Aleatoric Uncertainty (AU) remain largely invariant to these prompt changes because they depend on final answer variance rather than clarification space dynamics. Ultimately, prompt engineering serves as an efficient, non-intrusive approach to surface richer ambiguity signals without requiring fine-tuning or architectural modifications.
    \subsection{Effects of Batch Count}

    Evaluating the behavior of clarification dispersion as the number of independent clarification batches per input ($N$) increases reveals that repeated sampling allows large language models to explore a broader set of plausible interpretations on the AmbigQA dataset (Figure~\ref{fig:AUROC_N} appendix \ref{app:batch_size}). As $N$ grows, semantic dispersion among clarifications generally expands, strengthening the relationship between clarification behavior and underlying input ambiguity. The \texttt{o4-mini} model exhibits the most pronounced increase, with interpretive spread continuing to expand up to $N=10$. In contrast, models such as \texttt{gpt-4o-mini}, \texttt{qwen3-32b}, and \texttt{llama-4-scout-17b} achieve rapid gains within the first few batches, with semantic spread largely saturating beyond 5 to 6 batches. Overall, these findings demonstrate that while clarification diversity increases before reaching diminishing returns, both the quantity and semantic quality of generated clarifications are essential for capturing interpretive variation in LLMs.
    
\section{Conclusion}

This work presents a clarification-centered framework that directly evaluates natural language ambiguity in large language models by measuring the volume and semantic dispersion of generated clarification questions. Departing from traditional approaches that rely on downstream answer variability or self-reported confidence, this method isolates how models explore distinct query interpretations prior to final answer commitment. Across diverse model architectures and benchmarks, a robust behavioral pattern emerges: ambiguous inputs consistently elicit larger, semantically broader sets of clarifications, whereas unambiguous inputs yield fewer, highly homogeneous responses. Beyond demonstrating strong alignment with ground-truth ambiguity, this clarification-based signal operates with an order of magnitude fewer API calls than answer-ensembling baselines while remaining adaptable through prompt design. Ultimately, by establishing the clarification space as a direct externalization of model uncertainty, this study provides a principled, lightweight foundation for building more transparent, interpretable, and proactive conversational AI systems.

\section{Real World Impact}
Clarification dispersion offers a lightweight diagnostic to boost the transparency and interactional robustness of deployed LLMs in applications like conversational search, customer support, and coding assistants. By identifying underspecified queries before full generation, it enables proactive disambiguation that drastically reduces hallucinated or contextually inappropriate responses while consuming an order of magnitude fewer API calls than traditional answer-based uncertainty methods.

\section*{Limitations}
The study's scope is constrained by three main boundary conditions: its QQP-based similarity metric effectively measures factual questions but only approximates goal-oriented procedural instructions; existing benchmarks frame ambiguity as a binary trait rather than a continuous spectrum, pointing to the need for future human evaluation; and while computationally lighter than answer-ensembling, the metric's stability depends on stochastic sampling parameters like batch size and temperature, requiring deployment-specific calibration.

\bibliography{custom}

\newpage
\appendix

\section{Prompt Templates}
    To support analysis of how language models explore interpretive uncertainty, we design prompts that encourage the generation of diverse, semantically meaningful clarifications. Rather than focusing solely on optimizing downstream predictions, these prompts are crafted to elicit a broad range of plausible reinterpretations of an underspecified input, which is an essential behavior we analyze to understand how ambiguity is represented in the clarification space.

    Figure~\ref{fig:clarification-prompt} shows a prompt template used for question inputs. Inspired by prior work \citep{hou2024decomposing}, the prompt begins by outlining several common sources of ambiguity (e.g., vague entity references, unspecified properties, temporal or locational underspecification, and multiple valid answer types). By foregrounding these interpretive axes, the prompt guides the model to consider a wider range of potential meanings when formulating clarifications. In addition, a diversity instruction (highlighted in blue) explicitly encourages enumeration of all plausible clarification questions, thereby increasing the semantic coverage of the generated set. To avoid superficial reformulations, the instructions discourage yes/no or simple disambiguation prompts and instead require each clarification to be expressed as a standalone question. A small set of few-shot examples (shown in red), retrieved from similar cases in the AmbigQA training split, primes the model on the desired clarification behavior. Table~\ref{tab:examples_table_qa} provides representative target questions and associated examples.

    Figure~\ref{fig:inference_prompt_inst} (appendix) presents an analogous template for instruction-style inputs in the AmbigInst dataset. Instructions often contain ambiguity in goals, constraints, or task specifications that only become evident in specific contexts. This prompt explicitly asks the model to analyze whether the task description is underspecified or open to multiple interpretations when paired with a concrete input. The prompt encourages careful reasoning about potential ways the instruction could be made more precise and requests all distinct reformulations as standalone instructions. The structure promotes exhaustive exploration of plausible interpretive variations in the instruction–input interaction, which enriches the semantic diversity of generated clarifications. Such richness in clarification patterns provides evidence about the kinds of ambiguity present and the model’s interpretation strategies.

    These prompt designs emphasize generating interpretive variation and semantic breadth in clarification outputs, which are central to our analysis of ambiguity signals in the clarification space rather than in final model answers.

    \begin{figure}[htbp]
        \centering
        \scalebox{0.8}{%
        \begin{tcolorbox}[colback=white, colframe=black, title=Clarification Generation Prompt Template for the AmbigQA Dataset.]
        \small
        In what follows, you will be given some questions that might be ambiguous. These ambiguities can arise from various factors, including but not limited to:\\

        1. Ambiguous references to entities in the question.\\
        2. Multiple properties of objects/entities in the question leading to different interpretations.\\
        3. Ambiguities due to unclear timestamps.\\
        4. Ambiguities stemming from unclear locations.\\
        5. Multiple valid answer types based on the question.\\
        
        {[\color{blue}For an ambiguous question, you need to give every possible clarification so that you can explore every possible interpretation of the question.]} \\

        {[\color{magenta}For each question, you are to provide at least two distinct rephrasings that resolve these ambiguities.]}\\
        
        You should not seek further information or produce a binary (yes-no) question as a result of the clarification. Instead, you must create a direct question (wh-question) that aims to obtain a specific answer.\\
        
        We're going to give you some examples of possible clarifications. You only need to clarify the last question you're given.\\
        
        Important: Your output should be *nothing more* than this. Please format your responses as follows (with at least two rephrasings per question):\\
        
        Clarifications:\\
        1. [First rephrased question] \\
        2. [Second rephrased question] \\
        3. [Third rephrased question] \\
        ...\\
        
        If the original question is already clear and unambiguous, you should indicate this by stating, "No clarification needed."\\
        
        Now, follow the given examples and clarify the question.\\
        Here are some examples:\\
        {\color{red}\{FEWSHOT QUESTIONS WITH EXPECTED ANSWER\}}\\
        Here is the question you have to clarify:\\
        {\color{red}\{QUESTION\}}
        \end{tcolorbox}
        }
        \caption{Clarification generation prompt template for the AmbigQA dataset. The blue instruction is a "diversity instruction" that forces the LLM to generate more diverse clarifications to reduce redundancy. The magenta instruction is the regular instruction. The diversity and regular instructions are mutually exclusive, i.e. either one or the other is used. The red text between brackets represents parts that will be replaced by a) examples that demonstrate ambiguity and b) the question that the LLM should generate clarifications for.}
        \label{fig:clarification-prompt}
    \end{figure}

    \begin{figure}[htbp]
        \centering
        \scalebox{0.8}{%
        \begin{tcolorbox}[colback=white, colframe=black, title=Clarification Generation Prompt Template for the AmbigInst dataset.]
        \small
        \textbf{Objective}\\
        Analyze the given task description for ambiguities based on the description itself and the provided input question. If the task description is ambiguous, your task is to clarify it by interpreting the ambiguous concepts, specifying necessary conditions, or using other methods. Provide all possible disambiguations.\\
        
        \textbf{Important Rules}\\
        1. Perform detailed analyses before concluding whether the task description is clear or ambiguous.\\
        2. Output disambiguations in the specified format.\\
        3. Some seemingly unambiguous task descriptions are actually ambiguous given that particular input. So, do not forget to leverage the input to analyze whether the task description is underspecified.\\

        \textbf{Output Format}\\
        Your output should follow this format:\\
        
        Disambiguations:\\
        1. [One disambiguated task description]\\
        2. [Another disambiguated task description]\\
        3. [Yet another disambiguated task description]\\
        ...\\
        
        If the task description is clear and unambiguous, simply output:\\
        Disambiguations:\\
        1. No clarification needed.\\

        Here is the instruction you have to clarify:\\
        {\color{red}\{INSTRUCTION\}}
        \end{tcolorbox}
        }
        \caption{Clarification generation prompt template for the AmbigInst dataset.}
        \label{fig:inference_prompt_inst}
    \end{figure}
    \begin{table*}[]
        \centering
        \begin{tabular}{p{40em}}
            Ambiguous Examples \\
            \hline
            \hline\\
            Question : Where did the church of latter day saints originated ?\\
            
            Clarifications : \\
            -In what geographical area did the Church of Latter-day Saints originate ?\\
            - With what text did the Church of Latter-day Saints originate ? \\
            - Where did the key text of the Church of Latter-day Saints originate ? \\
            - With whom did the Church of Latter-day Saints originate ? \\
            \\
            \hline\\
            Question : Total us debt as a percentage of gdp ?\\
            Clarifications : \\
            -Total us debt as a percentage of gdp at the end of Obama's first presidency ?\\
            - Total us debt as a percentage of gdp at the end of Bush's first presidency ?\\
            - Total us debt as a percentage of gdp at the end of Bush's second presidency ? \\
            \\
            \hline\\
            Question : Difference between bid and offer in stock market ?\\
            Clarifications :\\
            -Difference between bid and offer in stock market, except in the case of a market maker ?\\
            -Difference between bid and offer in stock market in the case of a market maker ?\\
            \\
            \hline\\
            Question : Who holds the record for games played in the vfl/afl ?\\
            Clarifications :\\
            -Who holds the record for most career games played in VFL/AFL ?\\
            -Who holds the record for most games played and coached in the VFL/AFL ?\\
            -Which team holds the record for most games played ?\\
            \\

            \hline
            \hline
            Unambiguous Examples\\
            \hline
            \hline\\
            Question: What did uk soccer officials use before whistles ?\\
            Clarifications : No clarification needed.\\
            \\
            \hline\\
            Question : Where was the first mcdonald's opened outside of the us ?\\
            Clarifications : No clarification needed.\\
            \\
            \hline\\
             Question : Who wrote the song the man comes around ?\\
             Clarifications : No clarification needed.\\
            \\
            \hline\\
             Question : What is the parent company for all toyota divisions worldwide ?\\
             Clarifications : No clarification needed.\\
            \\
                                  
            \hline
        \end{tabular}
        \caption{Examples from the AmbigQA dataset.}
        \label{tab:examples_table_qa}
    \end{table*}

    \begin{table*}[]
        \centering
        \begin{tabular}{p{40em}}
            Ambiguous Examples \\
            \hline
            \hline
            Instruction : Calculate the average of the numbers in the given list, rounding to the nearest whole number.\\

            Input : 0.4, 0.6, 0.8\\
            
            Clarifications : \\
            -Calculate the average of the numbers in the given list, then round the final average to the nearest whole number.\\
            -Round each individual number in the given list to the nearest whole number first, then calculate the average of these rounded numbers.\\

            \\
            \hline
         
            Instruction : Sort the names alphabetically.\\

            Input : Anne Hathaway, Meryl Streep, Helena Bonham Carter, Daniel Day-Lewis \\
            
            Clarifications : \\
            -Sort the names alphabetically by the first name.\\
            -Sort the names alphabetically by the last name.\\
            \\
            \hline
            Instruction : Determine the square root of a number.\\

            Input : 144 \\
            
            Clarifications : \\
            -Determine the positive square root of a number.\\
            -Determine the negative square root of a number.\\
            -Determine both the positive and negative square roots of a number.\\
            \\
            \hline
            
            Instruction : Find the capital of a country.\\

            Input : Turkey\\
            
            Clarifications : \\
            -Find the political capital of a country.\\
            -Find the economic capital of a country.\\
            -Find the cultural capital of a country.\\
            \hline
            \hline
            Unambiguous Examples\\
            \hline
            \hline
            Instruction : Identify the first word, reading from left to right, in the input sentence that begins with the letter provided in brackets. If there is a one-letter word that matches the given letter, choose that word. The search for the word should be case-insensitive.\\
            
            Input : Mary likes herself. [l]\\
            
            Clarifications : No clarification needed.\\
            \\
            \hline
            
            Instruction : Pluralize the input English word (part-of-speech: noun).\\

            Input : day.\\
            
            Clarifications : No clarification needed.\\

            \\
            \hline
            
            Instruction : Identify the larger animal in the input.\\
            
            Input : cat, snail\\
            
            Clarifications : No clarification needed.\\

            \\
            \hline
            
            Instruction : Add the two numerical inputs together and output the result.\\
            
            Input : 0 8\\
            
            Clarifications : No clarification needed.\\                                  
            \hline
        \end{tabular}
        \caption{Examples from the AmbigInst dataset.}
        \label{tab:examples_table_inst}
    \end{table*}

    \section{Performance Analysis}
    \label{app:perf_analysis}
    
    \subsection{\textbf{Effects of Different Prompt Designs}}
    \label{app:prompt_effect}
    
\begin{figure}[t]
        \centering
        \begin{tikzpicture}
        \begin{axis}[
            ybar=0pt,
            bar width=12pt,
            ymin=0, ymax=5,
            ytick={1,2,3,4,5},
            ylabel={Mean number of clarifications per question},
            width=\linewidth,
            height=6cm,
            enlarge x limits=0.15,
            grid=major,
            grid style=dashed,
            symbolic x coords={o4-mini, gpt-4o-mini, llama-4-scout-17b, magistral-small,qwen3-32b},
            xtick=data,
            xticklabel style={
            font=\small,
            rotate=45,
            anchor=east},
            legend style={at={(0.5,1.1)}, anchor=south, legend columns=2},
            nodes near coords,
            nodes near coords style={font=\small},
            every node near coord/.append style={
                /pgf/number format/.cd,
                use comma,
                1000 sep={\,},
                fixed,
                precision=2
            },
            xticklabel style={font=\small},
        ]
        
        \addplot+[style={fill=black!30}] coordinates {
            (o4-mini, 2.758)
            (gpt-4o-mini, 2.767 )
            (llama-4-scout-17b, 2.639)
            (magistral-small, 2.841)
            (qwen3-32b, 2.172)
        
        };
        
        \addplot+[style={fill=gray!60}] coordinates {
            (o4-mini, 3.227)
            (gpt-4o-mini, 3.46)
            (llama-4-scout-17b, 3.449)
            (magistral-small, 4.103)
            (qwen3-32b, 2.721)
        
        };
        
        \legend{Regular, Diversified}
        \end{axis}
        \end{tikzpicture}
        \caption{Average number of clarifications for the regular prompt (blue) and the diversified prompt (red) on the AmbigQA dataset \citep{min2020ambigqa}.}
        \label{fig:diverse_num_cla}
    \end{figure}
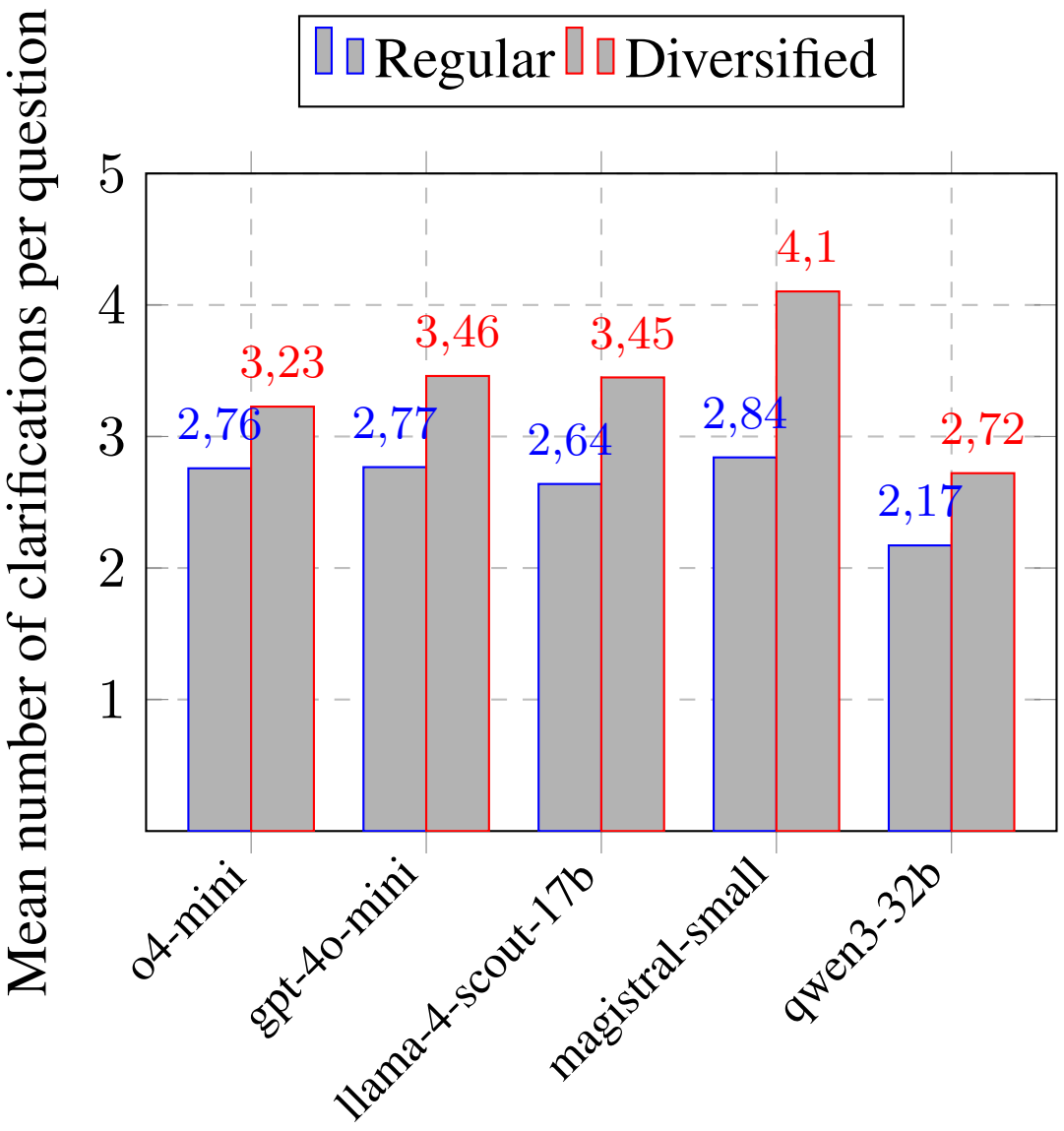

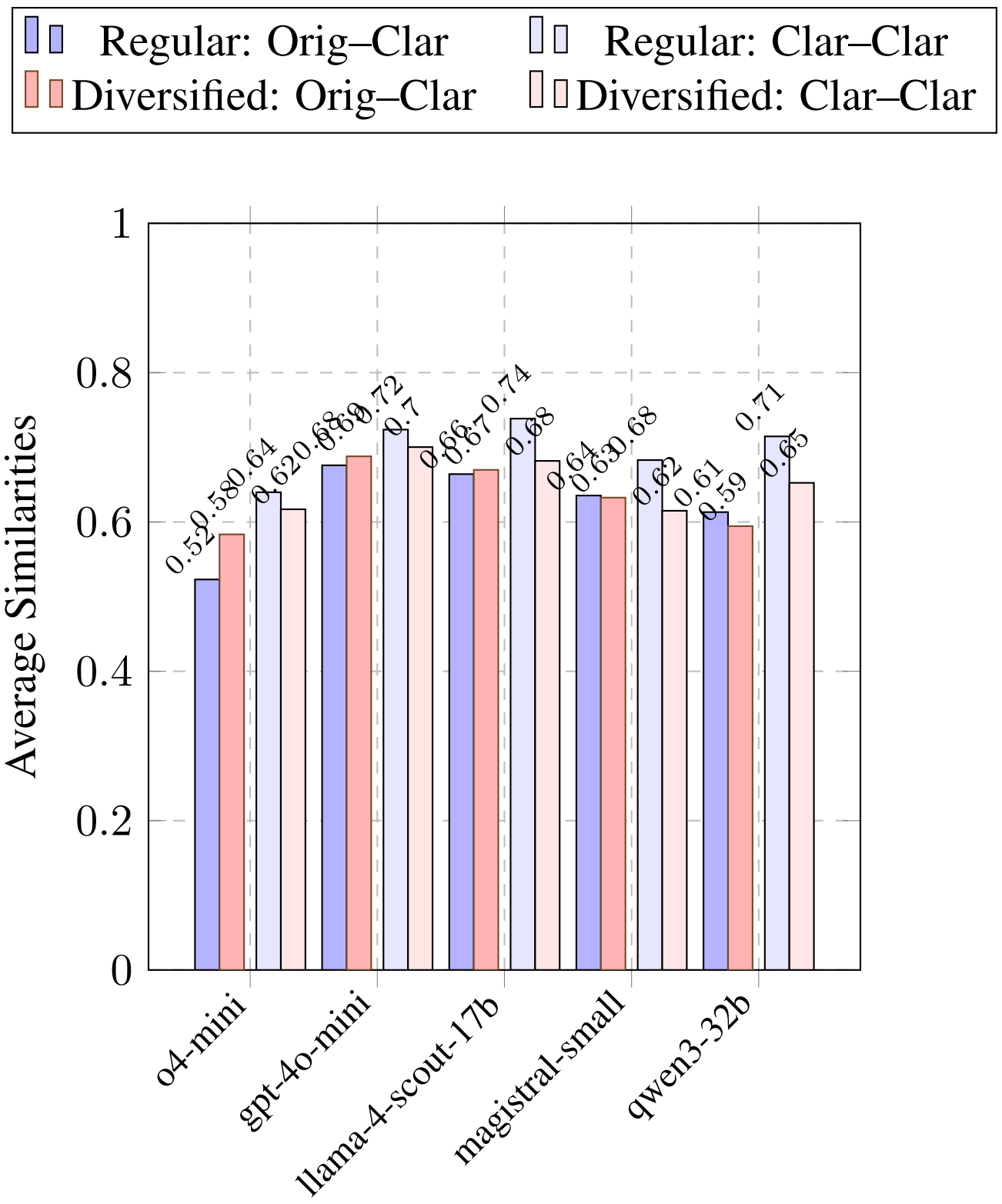
\begin{figure}[t]
    \centering
    \begin{tikzpicture}
    \begin{axis}[
        ybar,
        bar width=6pt,
        ymin=0, ymax=1,
        ylabel={Average Similarities},
        width=\linewidth,
        height=8cm,
        enlarge x limits=0.2,
        grid=major,
        grid style=dashed,
        symbolic x coords={o4-mini, gpt-4o-mini, llama-4-scout-17b, magistral-small, qwen3-32b},
        xtick=data,
        xticklabel style={font=\small, rotate=45, anchor=east},
        legend style={at={(0.5,1.12)}, anchor=south, legend columns=2,
            /tikz/every even column/.style={column sep=1em}},
        nodes near coords,
        nodes near coords style={font=\scriptsize, yshift=3pt,text=black,rotate=45},
        every node near coord/.append style={
            /pgf/number format/.cd,
            fixed,
            precision=2
        },
        bar shift=-9pt
    ]
    
    \addplot+[draw=black,fill=blue!30,bar shift=-10.5pt] coordinates {
        (o4-mini, 0.5230)
        (gpt-4o-mini, 0.6759)
        (llama-4-scout-17b, 0.6641)
        (magistral-small, 0.6354)
        (qwen3-32b, 0.6132)
    };

    \addplot+[draw=black,fill=blue!10, bar shift=4.5pt] coordinates {
        (o4-mini, 0.6398)
        (gpt-4o-mini, 0.7237)
        (llama-4-scout-17b, 0.7384)
        (magistral-small, 0.6829)
        (qwen3-32b, 0.7146)
    };
    
    \addplot+[fill=red!30, bar shift=-4.5pt] coordinates {
        (o4-mini, 0.5834)
        (gpt-4o-mini, 0.6879)
        (llama-4-scout-17b, 0.6698)
        (magistral-small, 0.6326)
        (qwen3-32b, 0.5944)
    };
    
    \addplot+[fill=red!10, bar shift=10.5pt] coordinates {
        (o4-mini, 0.6170)
        (gpt-4o-mini, 0.7003)
        (llama-4-scout-17b, 0.6818)
        (magistral-small, 0.6150)
        (qwen3-32b, 0.6524)
    };
    
    \addlegendentry{Regular: Orig–Clar}
    \addlegendentry{Regular: Clar–Clar}
    \addlegendentry{Diversified: Orig–Clar}
    \addlegendentry{Diversified: Clar–Clar}
    
    \end{axis}
    \end{tikzpicture}
    \caption{Comparison of average similarity scores between clarifications and original questions, and between clarifications themselves, for regular and diversified prompts.}
    \label{fig:diverse-sim-cla}
    \end{figure}

    In this section, we analyze how prompt design influences the interpretive variation patterns that emerge in clarification generation and how these patterns provide evidence about ambiguity representation in large language models. Figures \ref{fig:diverse_num_cla}, \ref{fig:diverse-sim-cla}, and Table \ref{tab:diverse-res-cla} break down the effects of including a diversity instruction in the clarification prompt on the quantity and semantic variation of the clarification space, as well as on ambiguity signals derived from those clarifications.
    
    \begin{itemize}
        \item \textit{Clarification Quantity and Semantic Spread}:  
        As shown in Figure \ref{fig:diverse_num_cla}, adding a diversity-oriented instruction leads to an increase in the number of clarifications generated per question across all evaluated models. On average, clarification counts increase by approximately 0.4 to 1.3 per query, with particularly notable increases for magistral-small (from 2.84 to 4.1) and llama-4-scout-17b. This pattern aligns with the expectation that explicit diversity prompts encourage models to explore a wider interpretation space for ambiguous inputs.
    
        Figure \ref{fig:diverse-sim-cla} further decomposes how semantic relationships shift under the diversified prompt:  
        (1) similarity between each clarification and the original question (Orig–Clar), and  
        (2) similarity among clarifications themselves (Clar–Clar). Under the diversity-oriented prompting condition, Clar–Clar similarity consistently decreases, indicating an increase in semantic dispersion across the set of clarifications. Meanwhile, Orig–Clar similarity remains relatively stable, suggesting that the clarifications remain anchored to the original query’s meaning while unfolding distinct interpretive trajectories. Together, these patterns reflect disciplined semantic exploration rather than incoherent or irrelevant variation.
    
        \item \textit{Influence on Ambiguity Signals}:  
        Table \ref{tab:diverse-res-cla} illustrates how these altered clarification patterns correspond to changes in ambiguity indicators derived from clarification behavior (clarification dispersion) versus answer variability signals. Clarification dispersion signals derived from the diversified prompt (CD-D) tend to align more strongly with ground-truth ambiguity than those from the baseline prompt (CD-R) for four of the five models. The exception is qwen3-32b, where the regular prompt achieves a slightly higher AUROC (0.676 vs. 0.652), although F1 scores are equivalent. This behavior is especially pronounced for o4-mini, where the dispersion pattern under the diversified prompt most distinctly reflects ambiguity levels present in the dataset. The weaker performance of CD-D for qwen3-32b may reflect model-specific sensitivity to prompt verbosity: the diversity instruction could either saturate this model’s generation behavior or shift it toward superficial lexical variation that the BERT-based similarity metric does not penalize sufficiently, thereby compressing the measured dispersion score.
    
        In contrast, ambiguity signals derived from answer variation (AU) show comparatively less sensitivity to prompt design. While AU under a diversified prompt (AU-D) occasionally exhibits small changes relative to the baseline (AU-R), these changes are neither as systematic nor as pronounced as those seen in clarification dispersion patterns. This contrast highlights that prompt-induced variation in the clarification space, rather than in final answers, more directly shapes the interpretive variation that CD captures.
    \end{itemize}
    
    Taken together, these findings suggest that prompt design plays a significant role in shaping the semantic richness and interpretive coverage of generated clarifications. By nudging models toward broader exploration of plausible readings, diversity-oriented prompts reinforce the connection between clarification behavior and ambiguity signals, providing richer behavioral evidence for how LLMs represent and respond to ambiguous language.

    \begin{table}[t]
    \centering
    \footnotesize 
    \setlength{\tabcolsep}{4pt} 
    \begin{tabular}{l l c c}
    \toprule
    \textbf{Model} & \textbf{Method} & \textbf{AUROC} & \textbf{F1} \\
    \midrule
    \multirow{2}{*}{o4-mini}    
      & CD (D) & \textbf{0.727 $\pm$ 0.014}  & 0.736 $\pm$ 0.009 \\
      & AU (D) & 0.623 $\pm$ 0.040 & 0.674 $\pm$ 0.007 \\
      & CD (R) & 0.702 $\pm$ 0.015 & 0.730 $\pm$ 0.014 \\
      & AU (R) & 0.628 $\pm$ 0.017 & 0.685 $\pm$ 0.018 \\

    \cmidrule(lr){1-4}
    \multirow{2}{*}{Gpt-4o-mini} 
      & CD (D) & 0.652 $\pm$ 0.024 & 0.690 $\pm$ 0.016 \\
      & AU (D) & 0.574 $\pm$ 0.025 & 0.667 $\pm$ 0.000 \\
      & CD (R) & 0.612 $\pm$ 0.010 & 0.686 $\pm$ 0.008 \\
      & AU (R) & 0.565 $\pm$ 0.028 & 0.667 $\pm$ 0.000 \\
    \cmidrule(lr){1-4}
    \multirow{2}{*}{Llama-4-scout-17b} 
      & CD (D) & 0.645 $\pm$ 0.016 & 0.687 $\pm$ 0.008 \\
      & AU (D) & 0.672 $\pm$ 0.028 & 0.700 $\pm$ 0.025 \\
      & CD (R) & 0.634 $\pm$ 0.019 & 0.681 $\pm$ 0.004 \\
      & AU (R) & 0.617 $\pm$ 0.036 & 0.677 $\pm$ 0.021 \\
    \cmidrule(lr){1-4}
    \multirow{2}{*}{Magistral-small} 
       & CD (D) & 0.658 $\pm$ 0.018 & 0.692 $\pm$ 0.005 \\
      & AU (D) & 0.639 $\pm$ 0.033 & 0.675 $\pm$ 0.010 \\
      & CD (R) & 0.618 $\pm$ 0.021 & 0.683 $\pm$ 0.013 \\
      & AU (R) & 0.659 $\pm$ 0.018 & 0.672 $\pm$ 0.009 \\
    \cmidrule(lr){1-4}
    \multirow{2}{*}{Qwen3-32b} 
      & CD (D) & 0.652 $\pm$ 0.008 & 0.692 $\pm$ 0.006 \\
      & AU (D) & 0.646 $\pm$ 0.020 & 0.669 $\pm$ 0.004 \\
      & CD (R) & 0.676 $\pm$ 0.015 & 0.692 $\pm$ 0.005 \\
      & AU (R) & 0.629 $\pm$ 0.021 & 0.667 $\pm$ 0.000 \\
    \bottomrule
    \end{tabular}
    \caption{Mean $\pm$ std of AUROC and F1 scores for each model and prompt (Diversified (D), Regular (R)) on the AMBIGQA dataset (200 questions) for ambiguity detection.}
    \label{tab:diverse-res-cla}
    \end{table}

    \subsection{\textbf{\textit{Computational Complexity and Interpretive Analysis}}}
    \label{app:complexity}
    
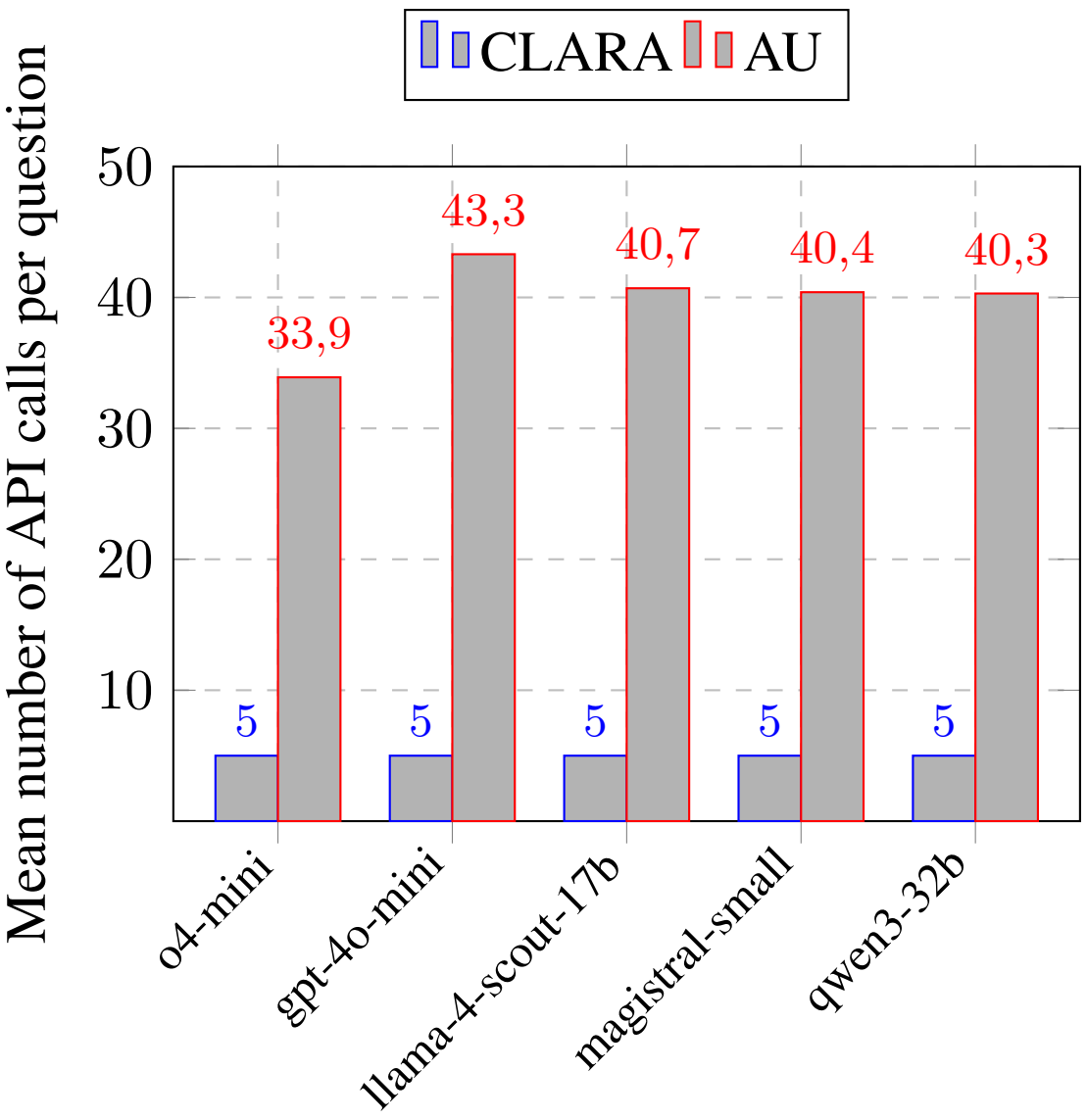
\begin{figure}[t]
        \centering
        \begin{tikzpicture}
        \begin{axis}[
            ybar=0pt,
            bar width=12pt,
            ymin=0, ymax=50,
            ytick={10,20,30,40,50},
            ylabel={Mean number of API calls per question},
            width=\linewidth,
            height=6cm,
            enlarge x limits=0.15,
            grid=major,
            grid style=dashed,
            symbolic x coords={o4-mini, gpt-4o-mini, llama-4-scout-17b, magistral-small,qwen3-32b},
            xtick=data,
            xticklabel style={
            font=\small,
            rotate=45,
            anchor=east},
            legend style={at={(0.5,1.1)}, anchor=south, legend columns=2},
            nodes near coords,
            nodes near coords style={font=\small},
            every node near coord/.append style={
                /pgf/number format/.cd,
                use comma,
                1000 sep={\,},
                fixed,
                precision=2
            },
            xticklabel style={font=\small},
        ]
        
        \addplot+[style={fill=black!30}] coordinates {
            (o4-mini, 5)
            (gpt-4o-mini, 5)
            (llama-4-scout-17b, 5)
            (magistral-small, 5)
            (qwen3-32b, 5)
        
        };
        
        \addplot+[style={fill=gray!60}] coordinates {
            (o4-mini, 33.9)
            (gpt-4o-mini, 43.3)
            (llama-4-scout-17b, 40.7)
            (magistral-small, 40.4)
            (qwen3-32b, 40.3)
        
        };
        
        \legend{CLARA, AU}
        \end{axis}
        \end{tikzpicture}
        \caption{Average number of API calls for the CD method (blue) and the AU method (red) on the AmbigQA dataset \citep{min2020ambigqa}.}
        \label{fig:API-call-per-method}
        \end{figure}

    Figure~\ref{fig:API-call-per-method} compares the average number of API calls per query required by two ambiguity analysis paradigms: clarification-based dispersion (CD) and aleatoric uncertainty (AU). Rather than framing this purely as a cost metric, we emphasize how computational requirements influence the *scope and stability* of ambiguity signals that can be observed.
    
    Across models, CD requires a fixed and modest number of prompt completions per query (5 clarification batches), enabling consistent sampling of the clarification space with minimal overhead. In contrast, AU’s answer-ensembling strategy demands many more completions, often between ~33.9 and ~43.3 calls per query depending on model behavior, because it must generate multiple clarification sets and then obtain answers for each. This design multiplies interactions with the model and expands the set of generated outputs needed to derive answer variability.
    
    From a characterization perspective, this difference matters for two reasons:
    
    \begin{itemize}
        \item \textbf{Breadth of Interpretive Sampling:} CD’s lightweight sampling of the clarification space emphasizes direct behavior in how models explore alternative readings, without conflating interpretive variation with the complexities of answer generation. By focusing on a small, stable set of clarifications, we avoid the combinatorial explosion of sampling that arises in answer-based pipelines, making it easier to attribute observed variation directly to interpretive patterns.
    
        \item \textbf{Stability of Ambiguity Signals:} With fewer API calls and clearer separation between clarification generation and downstream analysis, ambiguity signals based on semantic spread exhibit lower variability across repeated runs (as reflected in Table~\ref{tab:merged-results}). In high-volume or noisy querying regimes, methods that require many responses can compound stochastic effects in generation, making it harder to isolate behavioral patterns attributable to ambiguity versus sampling noise.
    \end{itemize}
    
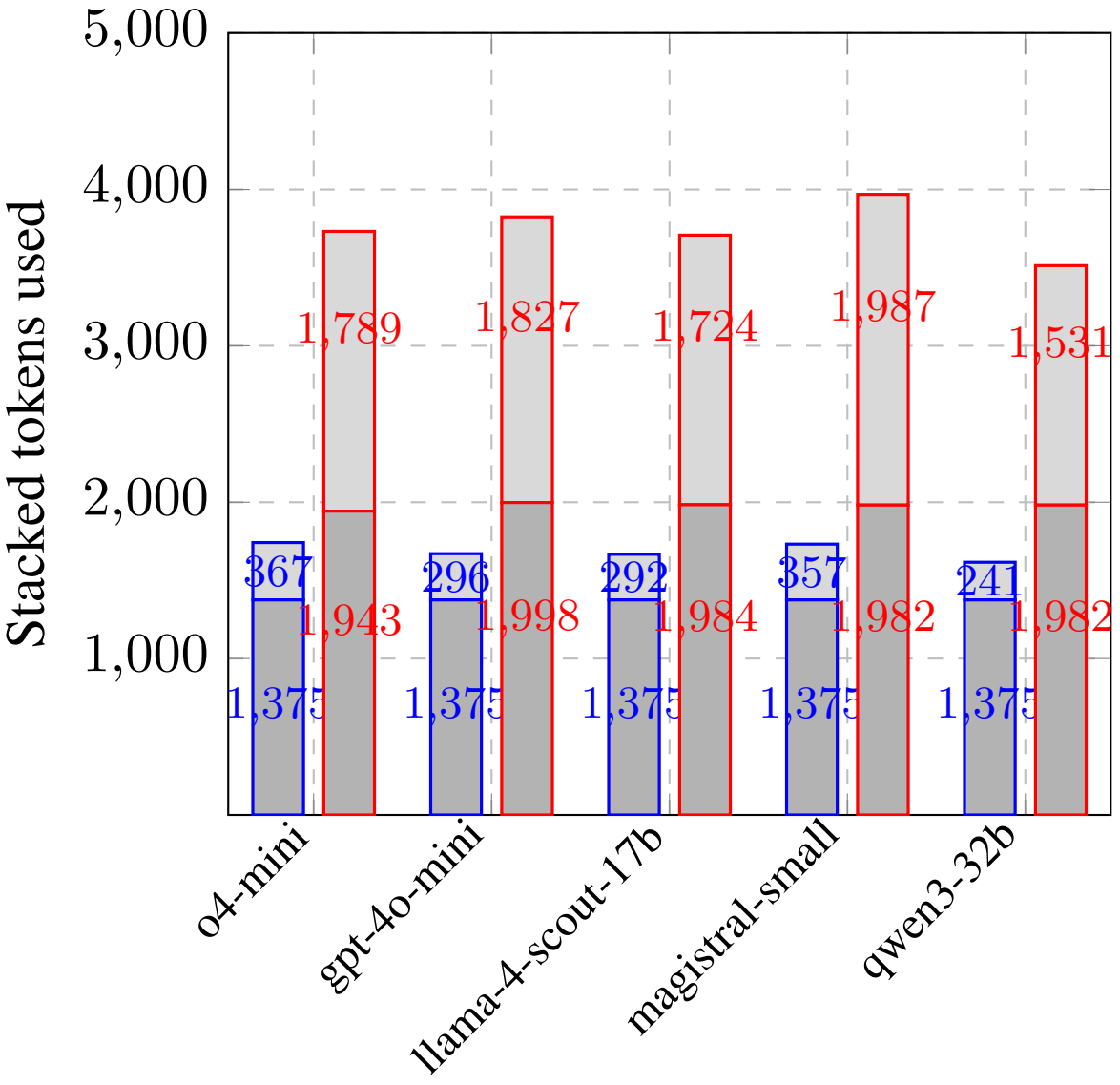
\begin{figure}[t]
    \centering
    \begin{tikzpicture}
    
    \begin{axis}[
        ybar stacked,
        bar width=10pt,
        ymin=0, ymax=5000,
        ytick={1000,2000,3000,4000,5000},
        ylabel={Stacked tokens used},
        width=\linewidth,
        height=7cm,
        enlarge x limits=0.12,
        grid=major,
        grid style=dashed,
        symbolic x coords={o4-mini, gpt-4o-mini, llama-4-scout-17b, magistral-small, qwen3-32b},
        xtick=data,
        xticklabel style={
            font=\small,
            rotate=45,
            anchor=east
        },
        legend style={
            at={(0.5,1.1)},
            anchor=south,
            legend columns=2
        },
        nodes near coords,
        nodes near coords style={font=\small, color=blue},
        every node near coord/.append style={
            /pgf/number format/.cd,
            fixed,
            precision=2
        },
        xticklabel style={font=\small},
        bar shift={-7pt},
    ]
    
    \addplot+[fill=black!30, draw=blue, semithick] coordinates {
        (o4-mini, 1375)
        (gpt-4o-mini, 1375)
        (llama-4-scout-17b, 1375)
        (magistral-small, 1375)
        (qwen3-32b, 1375)
    };
    \addplot+[fill=gray!30, draw=blue, semithick] coordinates {
        (o4-mini, 367)
        (gpt-4o-mini, 296)
        (llama-4-scout-17b, 292)
        (magistral-small, 357)
        (qwen3-32b, 241)
    };
    
    \end{axis}
    
    \begin{axis}[
        ybar stacked,
        bar width=10pt,
        ymin=0, ymax=5000,
        hide y axis,
        axis x line=none,
        axis y line=none,
        symbolic x coords={o4-mini, gpt-4o-mini, llama-4-scout-17b, magistral-small, qwen3-32b},
        xtick=data,
        height=7cm,
        width=\linewidth,
        xticklabels={,,,,},
        yticklabel style={yshift=2pt},
        bar shift={7pt},
        enlarge x limits=0.12,
        nodes near coords,
        nodes near coords style={font=\small, color=red, anchor=south},
        every node near coord/.append style={
            /pgf/number format/.cd,
            fixed,
            precision=2,
        },
    ]
    
    \addplot+[fill=black!30, draw=red, semithick] coordinates {
        (o4-mini, 1943)
        (gpt-4o-mini, 1998)
        (llama-4-scout-17b, 1984)
        (magistral-small, 1982)
        (qwen3-32b, 1982)
    };
    \addplot+[fill=gray!30, draw=red, semithick] coordinates {
        (o4-mini, 1789)
        (gpt-4o-mini, 1827)
        (llama-4-scout-17b, 1724)
        (magistral-small, 1987)
        (qwen3-32b, 1531)
    };
    
    \end{axis}
    
    \end{tikzpicture}
    \caption{Stacked input and output tokens per model (gray: input tokens, black: output tokens). CD (left, blue outline) and AU (right, red outline).}

    \label{fig:clarification-bar-pairs}
    \end{figure}

    In addition to call count, token usage shown in Figure~\ref{fig:clarification-bar-pairs} (appendix), further reflects differences in how interpretive behavior is captured. Clarification-focused analysis involves a consistent, compact token footprint because it relies on a fixed number of batches and does not incur the additional token cost of generating full answers. In contrast, answer-based pipelines increase token consumption both through repeated clarifications and through the subsequent generation of answers, which often are longer and more variable in structure.
    
    From an interpretive behavior analysis perspective, these differences in computational complexity reflect underlying methodological trade-offs rather than merely implementation details. Clarification-centric approaches allow for more direct and scalable examination of how models explore alternative interpretations, while answer-centric methods rely on higher computational cost to derive ambiguity signals that may also incorporate effects from downstream, task-specific answer generation.

    \subsection{Effects of Batch Count}
    \label{app:batch_size}
\begin{figure}
        \centering
        \begin{tikzpicture}
        \begin{axis}[
            width=8cm,
            height=6cm,
            xlabel={Number of batch of clarifications},
            ylabel={AUROC score},
            legend style={at={(0.5,1.05)}, anchor=south, legend columns=3},
            xtick={1,2,...,10},
            ymin=0.59, ymax=0.74,
            grid=both,
            major grid style={line width=.2pt,draw=gray!50},
            minor grid style={line width=.1pt,draw=gray!20},
            tick label style={font=\scriptsize},
            label style={font=\scriptsize},
        ]
        
        \addplot+[mark=*, thick, color=black, mark options={fill=black, draw=none}] coordinates {
            (1, 0.6798) (2, 0.7075) (3, 0.7183) (4, 0.7252)
            (5, 0.7290) (6, 0.7320) (7, 0.7343) (8, 0.7356)
            (9, 0.7373) (10, 0.7387)
        };
        \addlegendentry{o4-mini}
        
        \addplot+[mark=square*, thick, color=blue!70!black, mark options={fill=blue!70!black, draw=none}] coordinates {
            (1, 0.6266) (2, 0.6413) (3, 0.6503) (4, 0.6537)
            (5, 0.6575) (6, 0.6587) (7, 0.6609) (8, 0.6609)
            (9, 0.6614) (10, 0.6626)
        };
        \addlegendentry{Gpt-4o}
        
        \addplot+[mark=triangle*, thick, color=red!60!black, mark options={fill=red!60!black, draw=none}] coordinates {
            (1, 0.5988) (2, 0.6189) (3, 0.6297) (4, 0.6367)
            (5, 0.6432) (6, 0.6478) (7, 00.6498) (8, 0.6527)
            (9, 0.6549) (10, 0.6574)
        };
        \addlegendentry{Magistral}
        
        \addplot+[mark=diamond*, thick, color=green!50!black, mark options={fill=green!50!black, draw=none}] coordinates {
            (1, 0.6235) (2, 0.6330) (3, 0.6368) (4, 0.6398)
            (5, 0.6416) (6, 0.6429) (7, 0.6430) (8, 0.6443)
            (9, 0.6443) (10, 0.6444)
        };
        \addlegendentry{Llama-4-scout}
        
        \addplot+[mark=star, thick, color=purple!60!black, mark options={fill=purple!60!black, draw=none}] coordinates {
            (1, 0.6161) (2, 0.6400) (3, 0.6506) (4, 0.6568)
            (5, 0.6622) (6, 0.6646) (7, 0.6675) (8, 0.6702)
            (9, 0.67209) (10, 0.6730)
        };
        \addlegendentry{Qwen3-32b}
        
        \end{axis}
        \end{tikzpicture}
        \caption{Mean AUROC of CD using various LLMs versus the Number of Batches $N$ for the AmbigQA dataset.
        }
        \label{fig:AUROC_N}
    \end{figure}
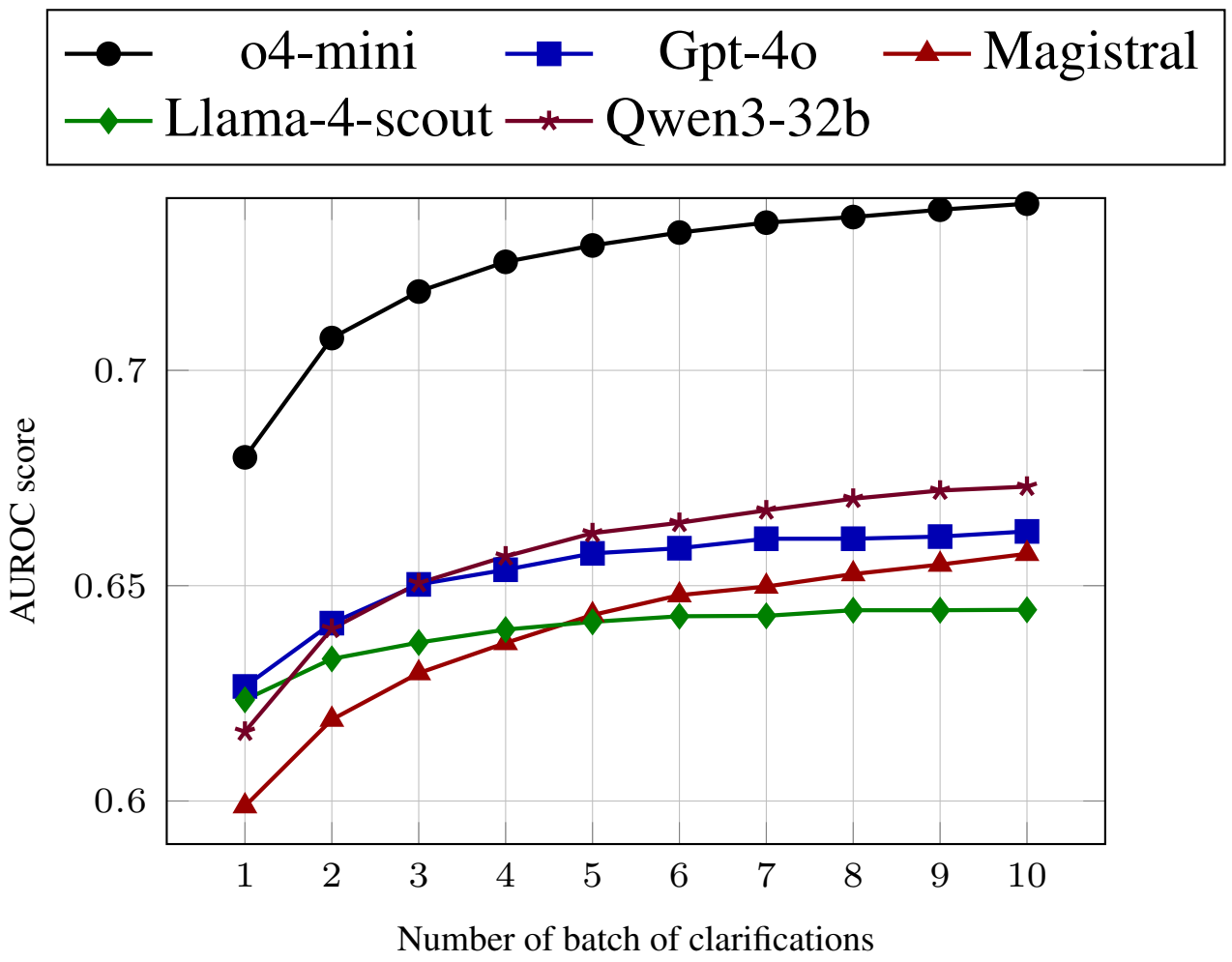

    Evaluating the behavior of clarification dispersion as the number of independent clarification batches per input ($N$) increases reveals that repeated sampling allows large language models to explore a broader set of plausible interpretations on the AmbigQA dataset (Figure~\ref{fig:AUROC_N}). As $N$ grows, semantic dispersion among clarifications generally expands, strengthening the relationship between clarification behavior and underlying input ambiguity. The \texttt{o4-mini} model exhibits the most pronounced increase, with interpretive spread continuing to expand up to $N=10$. In contrast, models such as \texttt{gpt-4o-mini}, \texttt{qwen3-32b}, and \texttt{llama-4-scout-17b} achieve rapid gains within the first few batches, with semantic spread largely saturating beyond 5 to 6 batches. Overall, these findings demonstrate that while clarification diversity increases before reaching diminishing returns, both the quantity and semantic quality of generated clarifications are essential for capturing interpretive variation in LLMs.
    
\end{document}